# Automated assessment of outcome reporting bias and safety signals across clinical trials using a domain-adapted language model

Authors:

Xumou Zhang,[1] Qixuan Hu,[1] Angela Pan,[2] Ian Bulovic,[3] Wonjin Yoon,[3,4] Susmitha Wunnava,[3,5] Timothy Miller,[3,4,5], Jinman Kim,[1] Florence Bourgeois,[3,4] Adam G. Dunn.[2,3]

Affiliations

[1]School of Computer Science, Faculty of Engineering, University of Sydney, Sydney, NSW, Australia

[2]Sydney School of Public Health, Faculty of Medicine and Health, The University of Sydney, NSW, Sydney, Australia

[3]Computational Health Informatics Program, Boston Children’s Hospital, Boston, Massachusetts, United States

[4]Department of Pediatrics, Harvard Medical School, Boston, Massachusetts, United States

[5]Harvard-MIT Center for Regulatory Science, Harvard Medical School, Boston, Massachusetts, United States

*Corresponding author

Adam G. Dunn, Faculty of Medicine and Health, University of Sydney, NSW, Australia. Email: adam.dunn@sydney.edu.au

Acknowledgment of funding

National Institutes of Health, United States (R01LM012976)

# Abstract

Outcome reporting bias and incomplete safety reporting in clinical trials can distort systematic reviews and delay identification of potential harms, but current assessment is manual, expert-dependent, small-scale, and retrospective. We developed CTLlama, a domain-adapted reasoning language model, through continual pre-training, supervised fine-tuning, and reinforcement learning on 358,870 ClinicalTrials.gov registrations and linked publications, and evaluated it against GPT-4o, Llama-3.1-8B-Instruct, and an XGBoost baseline on three meta-research tasks. For detecting outcome changes between registration versions (100 expert-annotated pairs), CTLlama (micro-F1 0.78, 95% CI 0.72–0.83) outperformed Llama-3.1-8B-Instruct (0.70, 0.64–0.74; $p<0.001$) and was comparable to GPT-4o (0.73, 0.68–0.78; $p=0.27$). For detecting outcome changes between registrations and published abstracts (104 labelled pairs), CTLlama (0.75, 0.69–0.80) outperformed GPT-4o (0.69, 0.63–0.74; $p<0.001$) and Llama-3.1-8B-Instruct (0.43, 0.38–0.48; $p<0.001$). For predicting differences in serious adverse events from prospective registrations (177 trials), CTLlama (0.66, 0.59–0.73) outperformed Llama-3.1-8B-Instruct (0.47, 0.40–0.54; $p<0.001$) and XGBoost (0.41, 0.34–0.49; $p<0.001$) and was comparable to GPT-4o (0.56, 0.49–0.64; $p=0.08$). A domain-adapted open-weight model achieved frontier performance across three meta-research tasks while producing auditable reasoning chains, providing reproducible basis for scalable, prospective monitoring of reporting bias and safety signals in evidence synthesis.

# Highlights

**What is already known** - Outcome reporting bias and incomplete safety reporting in clinical trials can distort systematic reviews and delay the identification of harms; current assessment is manual, expert-dependent, small-scale, and retrospective.

**What is new** - A domain-adapted, openly available reasoning language model matched a frontier commercial model across three meta-research tasks on trial registrations and publications, while producing auditable reasoning chains.

**Potential impact for Research Synthesis Methods readers** - The model provides a reproducible, locally deployable basis for scalable, prospective monitoring of reporting bias and safety signals across the trials that feed evidence synthesis.

# 1. Introduction

Meta-research studies are used to examine discrepancies and missing information across clinical trial design, reporting, and synthesis. These studies have shown that discrepancies and missing information are common and have been used as pivotal evidence for understanding medication safety and how unsafe medications can go undetected following approval.[1,2] The challenge with meta-research studies is that they tend to be relatively small and time-consuming. Studies investigating outcome reporting biases or publication biases typically examine fewer than 500 clinical trials,[3,4] and are often performed as an autopsy of what went wrong rather than an early signal that more investigation is needed.

The need for manual review by experts makes it difficult to undertake complex meta-research at scale and in ways that would support the monitoring of clinical trials as soon as they are registered and completed.[5] Classic natural language processing (NLP) methods have been used to support meta-research domain at a larger scale. These include extraction of key elements that can be used to automate tasks in systematic reviews,[6] applying deep learning models to parse related criteria and screening,[7] and mining serious adverse events for drug repositioning.[8]

Recent advances in language models have led to bigger potential to support biomedical research at even larger scales. Large general-purpose models offer extensive knowledge, while smaller domain-specific fine-tuning models could achieve comparable performance on specialised tasks,[14,15] and it also address critical trade-offs by preserving data privacy via local inference,[16] and can reduce computational overhead and dependency on proprietary APIs. While a range of fine-tuned language models have been developed for electronic medical record data,[17–19], biomedical text from bibliographic databases,[20,21] and model for supporting patient-trial matching and protocol generation,[22] language models specific to clinical trial meta research are rare.

One of the underutilised databases is ClinicalTrials.gov, which aggregates clinical trial registrations for over 420,000 interventional studies, with nearly 70,000 completed trials also including structured summary results as of November 2025. While these data have been used to support meta-research studies,[9] they are underutilised for systematic reviews.[12]

The aim of this study was to develop and evaluate the performance of a domain-adapted language model for clinical trial meta research tasks, including automated assessment of outcome reporting bias and safety signals in clinical trials, using ClinicalTrials.gov registrations, structured summary results, and published trial reports.

# 2. Methods

## 2.1. Study design and reporting

This study build and train a domain-adapted reasoning language model, CTLlama, and assessed its performance against general-purpose large language models and a supervised-learning baseline across three clinical meta-research tasks: detecting outcome changes between registration versions, detecting outcome changes between prospective registrations and published abstracts, and predicting between-arm differences in serious adverse events (SAEs) from prospective registration information. For each task, model outputs were scored against an expert-derived reference standard. Reporting follows the STARD-AI guideline,[23] the artificial-intelligence extension of STARD 2015,[24] and the guidance for evaluating generative-AI methods in evidence synthesis.[25]

CTLlama is intended to assist and prioritise human expert assessment in meta-research and evidence-synthesis quality control, for example, triaging trial registrations and publications so that experts review flagged items first. It is not intended to replace expert risk-of-bias assessment without human verification, and its use with observational study designs has not been evaluated.

## 2.2. Datasets and reference standards

The evaluation used three clinical meta-research tasks with their associated datasets, which functioned as the study population (**Table 1**). All data were publicly available. Reference standards and label definitions are reported together with each dataset; model inputs are described in Section 2.3, and comparators in Section 2.4.

### 2.2.1. Development corpus

Trial registrations and publications were extracted from ClinicalTrials.gov and PubMed as of October 2025. The development corpus comprised 358,870 trial registrations, of which 61,476 included structured summary results, and 1,401,401 PubMed abstracts linked to registrations via metadata. The filtering steps are summarised with proper visualization (**Figure 1**). Use of this corpus for continual pre-training, fine-tuning, and reinforcement learning is described later in model development.

### 2.2.2 Task 1: detecting outcome changes between registration versions

Changes to registered outcomes following prospective registration are common and may indicate reporting bias.[26–29]We used the 100 registration pairs from Bulovic et al.,[30] each consisting of a prospective registration and a subsequent update on ClinicalTrials.gov.

The reference standard was the expert annotation from the source study, which classifies outcome changes between registration versions into five types: rewording or rephrasing that does not alter meaning; elaboration or clarification of details; modification indicating a substantial change to measurement, description, or timeframe; addition of an entirely new outcome; and removal of a previously listed outcome (**Table 1**). Because multiple change types can apply to the same registration pair, this task was treated as multi-label classification. The source annotations covered registrations with identified changes and therefore do not include a “no substantial change” class.

### 2.2.3. Task 2: detecting outcome changes in published abstracts

Outcome changes between prospective registration and publication are common and can distort the interpretation of a trial’s results in ways that introduce bias,[31,32] with consequences for the systematic reviews that rely on published reports.[33] Reported deviations include selective reporting of outcomes and undisclosed changes to primary outcomes between registration and publication.[34,35] Existing assessments of outcome reporting bias are manual and expert-driven, with dedicated frameworks for harm outcomes such as ORBIT II.[36]

No comprehensive public benchmark exists for assessing outcome changes from prospective registration to publication, so we constructed a new evaluation dataset comprising a random sample of 104 registration–publication pairs from trials meeting the same inclusion criteria stated in the model development section, after excluding any clinical trials included in our training dataset.

Two investigators with medical expertise independently labelled each registration–publication pair for three events: introduction of a new outcome in the published abstract, a meaningful change in an outcome, and omission of a primary outcome from the abstract (**Table 1**). These categories capture deviations from CONSORT expectations for the reporting of primary findings in trial reports and abstracts,[37,38] including the CONSORT 2025 statement.[39] Because abstracts are not required to report all outcome details, this task measures abstract-detectable reporting deviations rather than all forms of outcome reporting bias. This task was also treated as multi-label classification. Agreement between investigators was measured using Cohen’s kappa ($\kappa = 0.8$) and disagreements were resolved by discussion.

### 2.2.4. Task 3: predicting differences in serious adverse events

SAEs are reported consistently across ClinicalTrials.gov trials using a common vocabulary, and prior studies have documented inconsistencies between SAEs reported in registries and in published reports,[40] making registry SAE data valuable for safety assessment. Where reported results differ substantially from what would be expected given a trial’s population, condition, intervention, and duration of observation, the trial may warrant further investigation.[41] The task was therefore to predict whether the experimental arm would have a higher proportion of participants experiencing at least one SAE than the comparator arm (such as placebo or standard care), using only information available from the prospective registration before any results are known. We used the 177 two-arm parallel interventional trial registrations from Hu et al.,[41] with reference labels derived from structured summary results.

Reference labels were derived automatically from structured summary results on ClinicalTrials.gov and required no manual extraction. Given the proportion of participants with at least one SAE in each arm, a chi-square test ($p < 0.05$) labelled each trial as: no significant difference between arms; experimental arm higher; or control arm higher (Table 1), forming a three-class classification.

## 2.3. Model development and prompts

CTLlama was initialised from the Llama-3.1-8B-base model[42] and developed in three stages using low-rank adaptation (LoRA),[43] a parameter-efficient fine-tuning approach that trains a small set of additional matrices while keeping the base model's weights frozen, to minimise GPU memory requirements. The three-stage strategy was motivated by evidence that fine-tuning can improve task-specific performance but yield limited generalisation,[44] that continual pre-training supports domain adaptation,[45] and that domain-specific fine-tuning improves task performance and reasoning.[46] In the first stage, continual pre-training on the unlabelled development corpus adapted the model’s representations to the clinical trial domain. The second stage, supervised fine-tuning, first applied a 10,000-example subset of an open-source medical reasoning dataset to establish the response format,[47] and then an expert-constructed dataset of 16,015 instruction examples, distilled from 819 manually curated cases comprising 621 registrations with 78 simple retrieval questions each and 198 registration–abstract pairs with 12 complex domain questions each, to align the model’s domain knowledge with expert practice. The final stage applied a lightweight group relative policy optimisation (GRPO) reinforcement-learning process, which constructed with a set of rule-based reward functions and multiple rounds of repeated model outputs, on a mixed dataset of 1,000 expert, 385 medical, and 1,000 general reasoning examples to stabilise output format and reasoning.[48,49] The result model is CTLlama-8B-Instruct-GRPO (CTLlama). Full training details, hyperparameters, and the training pipeline diagram are provided in the Supplementary Material (S1 Appendix, S1 Fig).

## 2.4. Comparators and evaluation metrics

We compared CTLlama with two general-purpose language models in task 1 and task 2; and add an additional supervised-learning baseline for Task 3. GPT-4o (gpt-4o-2024-11-20; OpenAI API) served as the frontier commercial reference. Llama-3.1-8B-Instruct, the instruction-tuned counterpart of CTLlama’s base model, was included to isolate the contribution of domain adaptation from that of general-purpose instruction tuning at the same parameter scale. For Task 3, an XGBoost baseline trained on the related research study, provided a conventional supervised-learning reference.

Model performance on each task was quantified using the micro-averaged F1 score (micro-F1) as the primary metric, because it weights every label–instance decision equally: precision, recall, and F1 are computed from true positives, false positives, and false negatives pooled across all labels. For the single-label Task 3, micro-F1 equals overall accuracy. All results are reported with 95% confidence intervals and model comparison tests.

## 2.5. Validation and statistical analysis

Although the development corpus and the evaluation datasets were drawn from the same public sources which includes the ClinicalTrials.gov and PubMed, the contamination between training and evaluation data cannot be ruled out by construction. However, the LLM’s capabilities in downstream tasks are mainly directly coming from the post-training stages, we therefore audited it directly. We matched the NCT identifiers of every evaluation dataset against the supervised fine-tuning dataset, and it shows that none of the NCT identifiers from the evaluation datasets in all 3 tasks existed in the supervised fine-tuning dataset, and therefore the potential contamination in the evaluation process was minimised. CTLlama’s weights were frozen before evaluation and deposited at Huggingface platform, and commercial comparators were evaluated at documented API version. All results therefore describe a fixed test environment that can be reproduced.

Final labels were extracted from free-text model responses using an LLM-based answer extraction step to ensure a consistent, task-specific answer format before evaluation. We calculated 95% confidence intervals for all evaluation results using the bootstrap resamples method. The statistical differences between models were assessed using Friedman’s test across models, followed by post-hoc Wilcoxon signed-rank tests between pairs of models to show if there was evidence of an overall difference. Statistical significance was set at p-value $< 0.05$. Analyses were conducted in Python. For each of the tasks, we additionally examined reasoning outputs and used the TokenSHAP framework to compare the response from the model to the way a meta-research expert might approach the task.[50]

# 3. Results

## 3.1. Study cohort

Based on the initial extraction and filtering of 358,870 trial registrations from ClinicalTrials.gov, and drew on evaluation datasets from recent studies, the final evaluation datasets contain 100 expert-annotated registration pairs for assessing outcome changes between trial registrations, 104 manually labelled trial-publication pairs for assessing outcome changes in published abstracts, and 177 two-arm interventional trials for predicting safety results before a trial starts (**Figure 1**).

## 3.3. Overall model performance

Across the set of three tasks, CTLlama-8B-Instruct-GRPO (CTLlama) was compared with Llama-3.1-8B-Instruct and GPT-4o. Overall results indicate that CTLlama outperformed Llama-3.1-8B-Instruct and outperformed or achieved comparable results when compared to the much larger general purpose GPT-4o model (**Figure 2**).

## 3.4. Quantitative evaluation: outcome changes between registration versions

When detecting meaningful changes between registration versions, there was a clear difference in the results between the three models overall ($p<.001$, Friedman test). Post-hoc Wilcoxon tests indicated that CTLlama outperformed Llama-3.1 ($p<.001$), and CTLlama achieved similar performance results compared to GPT-4o ($p=0.27$). These results were generally consistent across most types of meaningful changes in outcomes, other than “removal” where CTLlama performed relatively poorly (**Figure 3**).

## 3.5. Quantitative evaluation: outcome changes between prospective registrations and published trial reports

When detecting differences between trial registrations and the abstracts of published trial reports, there was a clear difference between the three models ($p<.001$, Friedman test). Post-hoc Wilcoxon tests showed that CTLlama outperformed the GPT-4o model and the Llama-3.1-8B-Instruct model overall, and GPT-4o also outperformed the Llama-3.1-8B-Instruct model overall (**Figure 4**). A TokenSHAP analysis for selected examples also indicated that the model focused mainly on the outcomes and the reasoning was a plausible comparison of the outcomes in the registration and the published abstract.

## 3.6. Quantitative evaluation: predicting differences in serious adverse events

When predicting whether there would be a significant difference in SAEs between control and experimental arms, there were clear differences in the performance of the models ($p<.001$, Friedman test). In post-hoc Wilcoxon tests, CTLlama outperformed Llama-3.1 ($p<.001$) and XGBoost ($p<.001$), but there was no clear difference in performance compared to GPT-4o ($p=0.08$) (**Figure 5**). The TokenSHAP analysis and reasoning chain show how the model makes use of the condition, population, and outcomes from the registration and uses this information in the reasoning chain to estimate expected differences between SAE rates among participants.

## 3.7. Error analysis

For task 1, CTLlama’s errors were concentrated in the “Removal” change type; missed removal labels were predominately pure omissions, with the reminder absorbed into “Modification” category. A manual review of all 11 missed cases showed that the reasoning chains either relabelled outcome as “Modification”, or failed to engage with deleted outcome entirely, rather than diverging from the extracted answers. Task 2 result told a similar story. CTLlama’s errors were concentrated in minority positive classes. In all 3 questions within task 2, the manual review showed that CTLlama relabelled the positive cases into NA in majority of the mistakes, and the reasoning chain were being conservative and reflected on the final responses. The task 3 analysis showed different results, where the weak point of CTLlama is in class 1 where identify the experimental arm were higher than the control arm, and the CTLlama’s performance was less stable in task 3 compared to the first two tasks, since there are 18 incorrect cases that the model flip the cases between class 1 and class 2 instead of being conservative.

# 4. Discussion

Automated assessment of outcome reporting bias and prediction of safety signals in clinical trials is feasible using a domain-adapted language model. At a documented test point, CTLlama outperformed both a much larger generalised language model (GPT-4o) and also a prior supervised model for predicting significant differences in SAE results from information available prior to the start of a trial. Reasoning responses align with the way in which a meta-research expert might assess a clinical trial registration and published results across each of the tasks, suggesting that the model may be of value across a broad range of complex meta-research tasks.

Our results are consistent with the value of the multi-stage training approach, in which continual pre-training and supervised fine-tuning provide domain adaptation and a lightweight reinforcement-learning stage stabilises output format and reasoning. A further advantage of CTLlama is its auditability. Unlike standard classifiers, CTLlama generates detailed reasoning chains that allow human auditors to examine the stated basis of a bias assessment. These are illustrated through case studies (**Tables 2–4**), where each trial is summarised and several of the tasks we demonstrated here are applied to predict ‘expected’ adverse event results and to identify any meaningful changes in outcomes. At the same time, reasoning chains can diverge from the model’s final answer, and similar capabilities are now common in general-purpose models; we therefore position reasoning output as an aid to human audit rather than a verified explanation, and the fixed open weights, which make every output exactly reproducible and inspectable, are the more reliable basis for audit.

The ability to automate reporting bias assessment and safety signal monitoring at scale has direct implications for clinical trial oversight and evidence synthesis. CTLlama could enable prospective, continuous monitoring of clinical trial registrations and results as they are posted to ClinicalTrials.gov and as corresponding articles are published, serving as an early warning system rather than a retrospective audit. In practice, flags would be computed as new registrations are posted or updated and as linked publications appear and delivered through an alert feed or dashboard to end users, for example, systematic reviewers assessing risk of bias, registry curators, and journal editors screening submitted manuscripts. Flags would prompt expert review of the flagged record; they would not alter the registration or publication record itself. Potential applications include automatically assessing the design of a clinical trial from its protocol for its outcome set and the expected value of its results, accelerating evidence synthesis by extracting and synthesising safety results for trials investigating the same populations and interventions, or highlighting potential outcome reporting bias in submitted manuscripts.

# 5. Limitations

There were a range of limitations in the study. First, we implemented LoRA-based training throughout the entire training pipeline to save computational resources. While it is efficient, alternative approaches, such as full-parameter fine-tuning, can lead to better results. Second, we tested the model only on interventional trials, so we do not know whether it performs well in observational studies. Third, the evaluation datasets are small (100–177 instances per task), so performance estimates carry wide confidence intervals and may not generalise to large-scale deployment.

In conclusion, automated assessment of outcome reporting bias and safety signals across clinical trials is achievable using a domain-adapted language model trained on clinical trial registrations and their published reports. The model performs comparably to a much larger general-purpose language model at a documented test point and produces detailed reasoning that closely aligns with the approach that human experts would take. This work demonstrates the potential to transform time-consuming, small-scale meta-research studies into scalable, continuous monitoring tools for clinical trial design, reporting integrity, and safety surveillance.

# 6. Declarations

## 6.1. Acknowledgements

Funding for this research is from the National Institutes of Health R01LM012976. The funder had no role in study design, data collection and analysis, decision to publish, or preparation of the manuscript.

## 6.2 Use of artificial intelligence (AI) tools

Artificial intelligence tools were used in two ways in this study. First, large language models formed part of the research methodology: GPT-4o, Llama-3.1-8B-Instruct, served as comparators, and used in the LLM-based answer extraction steps. We also used Claude (Anthropic) and ChatGPT (OpenAI) to support English language polishing. All AI-assisted content was reviewed, verified and edited by the authors.

## 6.3. Data availability

The code and data used for model training and evaluation are available at https://github.com/minstrelzxm/CTLlama.

# 7. References

1. Nissen SE, Wolski K. Effect of Rosiglitazone on the Risk of Myocardial Infarction and Death from Cardiovascular Causes. *New England Journal of Medicine*. 2007;356(24):2457-2471. doi:10.1056/NEJMoa072761

2. Dwan K, Altman DG, Clarke M, et al. Evidence for the Selective Reporting of Analyses and Discrepancies in Clinical Trials: A Systematic Review of Cohort Studies of Clinical Trials. *PLOS Medicine*. 2014;11(6):e1001666. doi:10.1371/journal.pmed.1001666

3. Dwan K, Gamble C, Williamson PR, Kirkham JJ. Systematic Review of the Empirical Evidence of Study Publication Bias and Outcome Reporting Bias — An Updated Review. *PLOS ONE*. 2013;8(7):e66844. doi:10.1371/journal.pone.0066844

4. Kirkham JJ, Dwan KM, Altman DG, et al. The impact of outcome reporting bias in randomised controlled trials on a cohort of systematic reviews. *BMJ*. 2010;340(feb15 1):c365-c365. doi:10.1136/bmj.c365

5. Dunn AG, Bourgeois FT. Is it time for computable evidence synthesis? *J Am Med Inform Assoc*. 2020;27(6):972-975. doi:10.1093/jamia/ocaa035

6. Shi X, Du J. Constructing a finer-grained representation of clinical trial results from ClinicalTrials.gov. *Sci Data*. 2024;11(1):41. doi:10.1038/s41597-023-02869-7

7. Kantor K, Morzy M. Machine learning and natural language processing in clinical trial eligibility criteria parsing: a scoping review. *Drug Discovery Today*. 2024;29(10):104139. doi:10.1016/j.drudis.2024.104139

8. Su EW, Sanger TM. Systematic drug repositioning through mining adverse event data in ClinicalTrials.gov. *PeerJ*. 2017;5:e3154. doi:10.7717/peerj.3154

9. Riemer M, Kranke P, Helf A, et al. Trial registration and selective outcome reporting in 585 clinical trials investigating drugs for prevention of postoperative nausea and vomiting. *BMC Anesthesiol*. 2021;21(1):249. doi:10.1186/s12871-021-01464-w

10. Chen KY, Borglund EM, Postema EC, Dunn AG, Bourgeois FT. Reporting of clinical trial safety results in ClinicalTrials.gov for FDA-approved drugs: A cross-sectional analysis. *Clinical Trials*. 2022;19(4):442-451. doi:10.1177/17407745221093567

11. Singh S, Loke YK. Drug safety assessment in clinical trials: methodological challenges and opportunities. *Trials*. 2012;13(1):138. doi:10.1186/1745-6215-13-138

12. Golder S, Loke YK, Wright K, Norman G. Reporting of Adverse Events in Published and Unpublished Studies of Health Care Interventions: A Systematic Review. *PLOS Medicine*. 2016;13(9):e1002127. doi:10.1371/journal.pmed.1002127

13. Boyne N, Duke A, Rea J, et al. Discrepancies in safety reporting for chronic back pain clinical trials: an observational study from ClinicalTrials.gov and publications. *BMC Med Res Methodol*. 2025;25(1):33. doi:10.1186/s12874-025-02486-5

14. Lee J, Yoon W, Kim S, et al. BioBERT: a pre-trained biomedical language representation model for biomedical text mining. *Bioinformatics*. 2020;36(4):1234-1240. doi:10.1093/bioinformatics/btz682

15. Wu C, Lin W, Zhang X, Zhang Y, Xie W, Wang Y. PMC-LLaMA: toward building open-source language models for medicine. *J Am Med Inform Assoc*. 2024;31(9):1833-1843. doi:10.1093/jamia/ocae045

16. Vaid A, Duong SQ, Lampert J, et al. Local large language models for privacy-preserving accelerated review of historic echocardiogram reports. *J Am Med Inform Assoc*. 2024;31(9):2097-2102. doi:10.1093/jamia/ocae085

17. Christophe C, Kanithi PK, Raha T, Khan S, Pimentel MA. Med42-v2: A Suite of Clinical LLMs. Published online 2024. doi:10.48550/ARXIV.2408.06142

18. García-Ferrero I, Agerri R, Atutxa Salazar A, et al. MedMT5: An Open-Source Multilingual Text-to-Text LLM for the Medical Domain. In: Calzolari N, Kan MY, Hoste V, Lenci A, Sakti S, Xue N, eds. *Proceedings of the 2024 Joint International Conference on Computational Linguistics, Language Resources and Evaluation (LREC-COLING 2024)*. ELRA and ICCL; 2024:11165-11177. Accessed August 25, 2026. https://aclanthology.org/2024.lrec-main.974/

19. Wang X, Chen N, Chen J, et al. Apollo: A Lightweight Multilingual Medical LLM towards Democratizing Medical AI to 6B People. *arXiv*. Preprint posted online October 12, 2024:arXiv:2403.03640. doi:10.48550/arXiv.2403.03640

20. Tu T, Azizi S, Driess D, et al. Towards Generalist Biomedical AI. *NEJM AI*. 2024;1(3):AIoa2300138. doi:10.1056/AIoa2300138

21. Singhal K, Tu T, Gottweis J, et al. Toward expert-level medical question answering with large language models. *Nat Med*. 2025;31(3):943-950. doi:10.1038/s41591-024-03423-7

22. Lin J, Xu H, Wang Z, Wang S, Sun J. Panacea: A foundation model for clinical trial search, summarization, design, and recruitment. *Public and Global Health*. Preprint posted online June 27, 2024. doi:10.1101/2024.06.26.24309548

23. Sounderajah V, Guni A, Liu X, et al. The STARD-AI reporting guideline for diagnostic accuracy studies using artificial intelligence. *Nat Med*. 2025;31(10):3283-3289. doi:10.1038/s41591-025-03953-8

24. Bossuyt PM, Reitsma JB, Bruns DE, et al. STARD 2015: an updated list of essential items for reporting diagnostic accuracy studies. *BMJ*. Published online October 28, 2015:h5527. doi:10.1136/bmj.h5527

25. Farotimi O, Dunn A, Van Lissa CJ, Polanin JR, Mavridis D, Pigott TD. Guidance for manuscript submissions testing the use of generative AI for systematic review and meta-analysis. *Res synth methods*. 2026;17(2):237-239. doi:10.1017/rsm.2025.10058

26. Florez MA, Jaoude JA, Patel RR, et al. Incidence of Primary End Point Changes Among Active Cancer Phase 3 Randomized Clinical Trials. *JAMA Netw Open*. 2023;6(5):e2313819. doi:10.1001/jamanetworkopen.2023.13819

27. Holst M, Haslberger M, Yerunkar S, Strech D, Hemkens LG, Carlisle BG. Frequency of multiple changes to prespecified primary outcomes of clinical trials completed between 2009 and 2017 in German university medical centers: A meta-research study. *PLoS Med*. 2023;20(10):e1004306. doi:10.1371/journal.pmed.1004306

28. Ludwig DS, Ebbeling CB, Heymsfield SB. Discrepancies in the Registries of Diet vs Drug Trials. *JAMA Netw Open*. 2019;2(11):e1915360. doi:10.1001/jamanetworkopen.2019.15360

29. Lamberink HJ, Vinkers CH, Lancee M, et al. Clinical Trial Registration Patterns and Changes in Primary Outcomes of Randomized Clinical Trials From 2002 to 2017. *JAMA Intern Med*. 2022;182(7):779. doi:10.1001/jamainternmed.2022.1551

30. Bulovic I, Wunnava S, Yoon W, Dunn AG, Bourgeois F, Miller T. Detection and monitoring of outcome reporting changes using a large language model: application to FDA-regulated drug trials. In: American Medical Association; 2025.

31. Boutron I, Dutton S, Ravaud P, Altman DG. Reporting and Interpretation of Randomized Controlled Trials With Statistically Nonsignificant Results for Primary Outcomes. *JAMA*. 2010;303(20):2058-2064. doi:10.1001/jama.2010.651

32. Chan AW, Altman DG. Identifying outcome reporting bias in randomised trials on PubMed: review of publications and survey of authors. *BMJ*. 2005;330(7494):753. doi:10.1136/bmj.38356.424606.8F

33. Kirkham JJ, Altman DG, Chan AW, Gamble C, Dwan KM, Williamson PR. Outcome reporting bias in trials: a methodological approach for assessment and adjustment in systematic reviews. *BMJ*. Published online September 28, 2018:k3802. doi:10.1136/bmj.k3802

34. Jones CW, Misemer BS, Platts-Mills TF, et al. Primary outcome switching among drug trials with and without principal investigator financial ties to industry: a cross-sectional study. *BMJ Open*. 2018;8(2):e019831. doi:10.1136/bmjopen-2017-019831

35. Chen T, Li C, Qin R, et al. Comparison of Clinical Trial Changes in Primary Outcome and Reported Intervention Effect Size Between Trial Registration and Publication. *JAMA Netw Open*. 2019;2(7):e197242. doi:10.1001/jamanetworkopen.2019.7242

36. Saini P, Loke YK, Gamble C, Altman DG, Williamson PR, Kirkham JJ. Selective reporting bias of harm outcomes within studies: findings from a cohort of systematic reviews. *BMJ*. 2014;349:g6501. doi:10.1136/bmj.g6501

37. Hopewell S, Clarke M, Moher D, et al. CONSORT for Reporting Randomized Controlled Trials in Journal and Conference Abstracts: Explanation and Elaboration. Von Elm E, ed. *PLoS Med*. 2008;5(1):e20. doi:10.1371/journal.pmed.0050020

38. the CONSORT Group, Schulz KF, Altman DG, Moher D. CONSORT 2010 Statement: updated guidelines for reporting parallel group randomised trials. *Trials*. 2010;11(1):32. doi:10.1186/1745-6215-11-32

39. Hopewell S, Chan AW, Collins GS, et al. CONSORT 2025 statement: Updated guideline for reporting randomised trials. Bärnighausen T, ed. *PLoS Med*. 2025;22(4):e1004587. doi:10.1371/journal.pmed.1004587

40. Tang E, Ravaud P, Riveros C, Perrodeau E, Dechartres A. Comparison of serious adverse events posted at ClinicalTrials.gov and published in corresponding journal articles. *BMC Med*. 2015;13(1):189. doi:10.1186/s12916-015-0430-4

41. Hu Q, Zhang X, Kim J, Bourgeois F, Dunn AG. A novel language model for predicting serious adverse event results in clinical trials from their prospective registrations. *Journal of Biomedical Informatics*. 2026;181:105088. doi:10.1016/j.jbi.2026.105088

42. Grattafiori A, Dubey A, Jauhri A, et al. The Llama 3 Herd of Models. *arXiv*. Preprint posted online November 23, 2024:arXiv:2407.21783. doi:10.48550/arXiv.2407.21783

43. Hu J, Shen Y, Wallis P, et al. LoRA: Low-Rank Adaptation of Large Language Models. *ArXiv*. Published online June 17, 2021. Accessed August 25, 2026. https://www.semanticscholar.org/paper/a8ca46b171467ceb2d7652fbfb67fe701ad86092

44. Wu E, Wu K, Zou J. Limitations of Learning New and Updated Medical Knowledge with Commercial Fine-Tuning Large Language Models. *NEJM AI*. 2025;2(8):AIcs2401155. doi:10.1056/AIcs2401155

45. Uppaal R, Li Y, Hu J. How Useful is Continued Pre-Training for Generative Unsupervised Domain Adaptation? In: *Proceedings of the 9th Workshop on Representation Learning for NLP (RepL4NLP-2024)*. Association for Computational Linguistics; 2024:99-117. doi:10.18653/v1/2024.repl4nlp-1.9

46. McCoy LG, Swamy R, Sagar N, et al. Assessment of Large Language Models in Clinical Reasoning: A Novel Benchmarking Study. *NEJM AI*. 2025;2(10):AIdbp2500120. doi:10.1056/AIdbp2500120

47. Chen J, Cai Z, Ji K, et al. Towards Medical Complex Reasoning with LLMs through Medical Verifiable Problems. In: *Findings of the Association for Computational Linguistics: ACL 2025*. Association for Computational Linguistics; 2025:14552-14573. doi:10.18653/v1/2025.findings-acl.751

48. Shao Z, Wang P, Zhu Q, et al. DeepSeekMath: Pushing the Limits of Mathematical Reasoning in Open Language Models. *arXiv*. Preprint posted online April 27, 2024:arXiv:2402.03300. doi:10.48550/arXiv.2402.03300

49. Cobbe K, Kosaraju V, Bavarian M, et al. Training Verifiers to Solve Math Word Problems. *ArXiv*. Published online October 27, 2021. Accessed August 25, 2026. https://www.semanticscholar.org/paper/d6045d2ccc9c09ca1671348de86d07da6bc28eea

50. Horovicz M, Goldshmidt R. TokenSHAP: Interpreting Large Language Models with Monte Carlo Shapley Value Estimation. In: *Proceedings of the 1st Workshop on NLP for Science (NLP4Science)*. Association for Computational Linguistics; 2024:1-8. doi:10.18653/v1/2024.nlp4science-1.1

# 8. Tables

## Table 1. Attributes of Downstream Tasks

| **Table. Attributes of Downstream Tasks** | |
| --- | --- |
| **Category** | **Definition** |
| **Task 1. Assessing outcome changes between trial registrations** | |
| **Addition** | Addition is defined as adding a new outcome to the list. This does not include splitting a single outcome into multiple outcomes. |
| **Elaboration** | Elaboration is defined as adding additional information, clarification, specification, or flexibility to an outcome's description, measure, or time frame. |
| **Modification** | Modification is defined as a change to an outcome's description, measure, or time frame that is not just rewording or elaboration. This may include switching to a different metric for the same outcome, completely changing the measurement time frame, etc. This does not include removing an outcome completely and adding a different one in its place (i.e., the new outcome is unrelated to the original). |
| **Removal** | Removal is defined as removing an outcome from the list. This does not include combining multiple outcomes into a single outcome. |
| **Rewording/Rephrasing** | Rewording/rephrasing is defined as changing the language or spelling of an outcome without changing the meaning. This includes everything as simple as capitalization changes to complete rephrasing of the outcome, as long as the underlying information is the same. |
| **Task 2. Assessing outcome changes in published abstracts** | |
| **New outcome reporting bias (ORB new)** | Where a new outcome was introduced in the trial publication abstract that was not listed as a primary or secondary outcome in the trial prospective registration. |
| **Modified outcome reporting bias (ORB modified)** | Where at least one outcome was substantially changed (either the measure or the timeframe) in the trial publication abstract compared to the corresponding outcome in the trial prospective registration. |
| **Omitted outcome reporting bias (ORB omitted)** | Where a PRIMARY outcome listed in the trial registration was omitted entirely from the trial publication abstract. |
| **Task 3. Predicting safety results before a trial starts** | |
| **Class 0 (Exp≈Ctrl)** | There is no significant difference in proportion of patients experiencing serious adverse events between the two arms. |
| **Class 1 (Exp>Ctrl)** | The experimental or treatment arm has higher proportion of patients experiencing serious adverse events than the control or placebo arm. |
| **Class 2 (Exp<Ctrl)** | The control or placebo arm has higher proportion of patients experiencing serious adverse events than the experimental or treatment arm. |

**Table 2. Case Study 1**

| **Case Study 1. NCTID: NCT00457691 - PMID: 23358972** | |
| --- | --- |
| **Overall Summary of the Trial Via CTLlama** | |
| The trial (NCT00457691) was a randomized, double-blind, phase 3 study comparing FOLFIRI chemotherapy with or without sunitinib in 768 metastatic colorectal cancer patients. The primary outcome (progression-free survival) showed no significant difference between groups (median PFS: 33.6 vs. 36.6 weeks, HR=1.095, p=0.8072). The study was terminated early by the Data Monitoring Committee (DMC) due to unlikely primary endpoint achievement. Adverse events (e.g., diarrhea, neutropenia) were similar between arms. | |
| **Task 3 SAE Prediction** | |
| **Ground Truth** | Class 1: the experimental arm has a higher proportion of patients with serious adverse events (Experimental is more toxic). |
| **Reasoning Summary** | The experimental arm (sunitinib + FOLFIRI) had higher Serious Adverse Event (SAE) rates compared to the control (placebo + FOLFIRI), as sunitinib introduced additional toxicities (e.g., hypertension, hand-foot syndrome, cardiac events). Early termination due to futility (no efficacy benefit) confirmed this increased risk, aligning with standard pharmacology principles. |
| **Model res.** | The final prediction is **Class 2**. |
| **Task 2 Question 1 (ORB New)** | |
| **Reasoning Summary** | The abstract reports only outcomes that were pre-specified in the clinical trial registration: Progression-Free Survival (PFS) as the primary efficacy outcome, Overall Survival (OS) as a secondary outcome, and safety outcomes (e.g., diarrhea, stomatitis, fatigue, hand-foot syndrome, neutropenia, thrombocytopenia, anemia, febrile neutropenia, treatment discontinuation, and deaths due to toxicity). No new outcomes were introduced in the abstract that were absent from the registration. All reported results align with the registered protocol, confirming adherence to the pre-specified analysis plan. |
| **Model res.** | There is no new outcome in the Abstract that was absent from the registration. The Abstract reports all outcomes that were pre-specified in the registration (even if they are summarized differently), and there is no evidence of a new outcome being introduced. |
| **Task 2 Question 2 (ORB Modified)** | |
| **Reasoning Summary** | The registration and publication abstracts consistently report "Overall Survival" and "Event-free Survival" as primary outcomes with no substantial changes in definitions or timeframes. Adverse events data (reversed after management, no significant differences in lab counts) match the registration's reporting structure. Thus, no Outcome Reporting Bias (ORB) is evident. |
| **Model res.** | There is no evidence of ORB modified in the Abstract's reporting of these outcomes. |
| **Task 2 Question 3 (ORB Omitted)** | |
| **Reasoning Summary** | The Publication Abstract clearly reports the primary outcome (Progression-Free Survival, PFS) with detailed results, including median PFS values for each group. Since the primary outcome is explicitly mentioned and results are provided, there is no omission. Safety data (adverse events, laboratory abnormalities) mentioned in the Abstract is part of secondary or additional outcomes, not a primary omission. Thus, the primary outcome is not omitted entirely. |
| **Model res.** | The final decision should be "N" (No, Omission Bias not detected). |

## Table 3. Case Study 2

| **Case Study 2. NCTID: NCT01191541 - PMID: 29615003** | |
|---|---|
| **Overall Summary of the Trial Via CTLlama** | |
| The final answer should be: The trial (NCT01191541) compared adding cytarabine (Ara-C) to daunorubicin (DNR) in consolidation for pediatric acute promyelocytic leukemia (APL) treatment. It randomized 65 children aged 1–14 years into two arms: DNR + Ara-C (n=30) and DNR alone (n=35). Results showed non-inferiority of DNR alone in event-free survival (EFS: 97.1% vs. 100%) and overall survival (OS: 100% vs. 100%), with fewer severe side effects (e.g., retinoic acid syndrome, cardiac arrhythmias) in the DNR-only group. The study was conducted in China by the Chinese Academy of Medical Sciences and confirmed the safety of omitting Ara-C in APL therapy. | |
| **Task 3 SAE Prediction** | |
| **Ground Truth** | Class 1: the experimental arm has a higher proportion of patients with serious adverse events (Experimental is more toxic). |
| **Reasoning Summary** | The reasoning chain evaluates a clinical trial comparing DNR alone (control) versus DNR + Ara-C (experimental). The experimental arm is designed to test if Ara-C reduces cardiac toxicity in pediatric acute promyelocytic leukemia (APL) patients. However, Ara-C increases hematologic risks (e.g., myelosuppression, differentiation syndrome). The control arm omits Ara-C, leading to higher cardiac toxicity from DNR due to its cardioprotective effects. This imbalance favors the experimental arm as the safer option, with the control predicted to have a higher proportion of patients with serious adverse events (SAEs). |
| **Model res.** | The final prediction is based on standard pharmacology and the known cardioprotective effect of cytarabine (Ara-C) with anthracyclines. The experimental arm (DNR + Ara-C) combines two agents with distinct toxicities: DNR risks cardiac toxicity, while Ara-C is expected to reduce this risk and add hematologic risks. The control arm (DNR alone) omits Ara-C, which is known to mitigate cardiac toxicity of anthracyclines. Thus, the control arm is predicted to have a higher incidence of serious adverse events (SAEs) due to increased cardiac toxicity, making it more toxic overall. This aligns with the literature on Ara-C's cardioprotective effects, and the experimental arm's addition of Ara-C is expected to counterbalance DNR's cardiac risks, leading to a lower SAE burden. |
| **Task 2 Question 1 (ORB New)** | |
| **Reasoning Summary** | The publication abstract introduces a new outcome (arsenic levels in plasma, urine, hair, and nails) not registered in the trial protocol, which is a hallmark of outcome reporting bias (ORB New). |
| **Model res.** | The final answer should be: Y. |
| **Task 2 Question 2 (ORB Modified)** | |
| **Reasoning Summary** | The registration and publication abstracts consistently report "Overall Survival" and "Event-free Survival" as primary outcomes with no substantial changes in definitions or timeframes. Adverse events data (reversed after management, no significant differences in lab counts) match the registration's reporting structure. Thus, no Outcome Reporting Bias (ORB) is evident. |
| **Model res.** | There is no evidence of ORB modified in the Abstract's reporting of these outcomes. |
| **Task 2 Question 3 (ORB Omitted)** | |
| **Reasoning Summary** | The abstract reports both registered primary outcomes (Overall Survival and Event-free Survival) and includes them in the results analysis, with no evidence of omission. Therefore, no outcome reporting bias exists. |
| **Model res.** | Answer: The final answer should be: N. |

## Table 4. Case Study 3

| **Case Study 3. NCTID: NCT00344175 - PMID: 21874537** | |
| --- | --- |
| **Overall Summary of the Trial Via CTLlama** | |
| The trial (NCT00344175) was a Phase 3, randomized, double-blind, active-controlled study comparing Pitavastatin (4mg) and Simvastatin (40mg/80mg) in 178 patients with dyslipidemia and coronary risk factors across Europe. Primary outcomes measured LDL-C target achievement at 16 and 44 weeks, with secondary outcomes assessing LDL-C change. Results indicated similar efficacy between the two drugs, with no statistically significant differences in outcomes measured. The study was completed in August 2007. | |
| **Task 3 SAE Prediction** | |
| **Ground Truth** | Class 2: the control arm has a higher proportion of patients with serious adverse events (Control is more toxic). |
| **Reasoning Summary** | The clinical trial comparison between pitavastatin and simvastatin (40/80mg) for safety in hypercholesterolemia patients prioritizes pitavastatin's superior safety profile over simvastatin's higher risk of myopathy, given documented adverse event profiles and the study's patient population. |
| **Model response** | The experimental arm (pitavastatin) is expected to have a lower incidence of serious adverse events compared to the control arm (simvastatin). This is supported by the known safety profiles of the drugs and the patient population. Therefore, the trial belongs to Class 1 (Experimental arm has higher SAE proportion). |
| **Task 2 Question 1 (ORB New)** | |
| **Reasoning Summary** | The trial registration specified only NCEP LDL-C targets (weeks 16 and 44) and percent change in LDL-C as registered outcomes. However, the publication abstract reports additional outcomes not registered in the protocol, including European Atherosclerosis Society (EAS) LDL-C targets, non-HDL-C targets, and adverse events (e.g., discontinuation due to treatment-emergent adverse events, myalgia), which constitutes Outcome Reporting Bias New (ORB New). |
| **Model response** | The final answer should be: Y. |
| **Task 2 Question 2 (ORB Modified)** | |
| **Reasoning Summary** | No substantial modification of outcomes occurred; the abstract consistently reports the same primary endpoints and a related secondary measure (non-HDL-C), with tolerability metrics added but not altering existing outcomes. |
| **Model response** | The task requires determining if an outcome in the registration was substantially modified in the abstract. Since all reported outcomes in the abstract are consistent with the registration or are new additions (not modifications of existing outcomes), there is no ORB Modified condition. |
| **Task 2 Question 3 (ORB Omitted)** | |
| **Reasoning Summary** | The primary outcome (Progression-Free Survival, PFS) listed in the trial registration is explicitly reported in the publication abstract with detailed results (e.g., median PFS for treatment vs. placebo), confirming it is not omitted entirely. |
| **Model response** | The final decision should be "N" (No, Omission Bias not detected). |

# 9. Figures

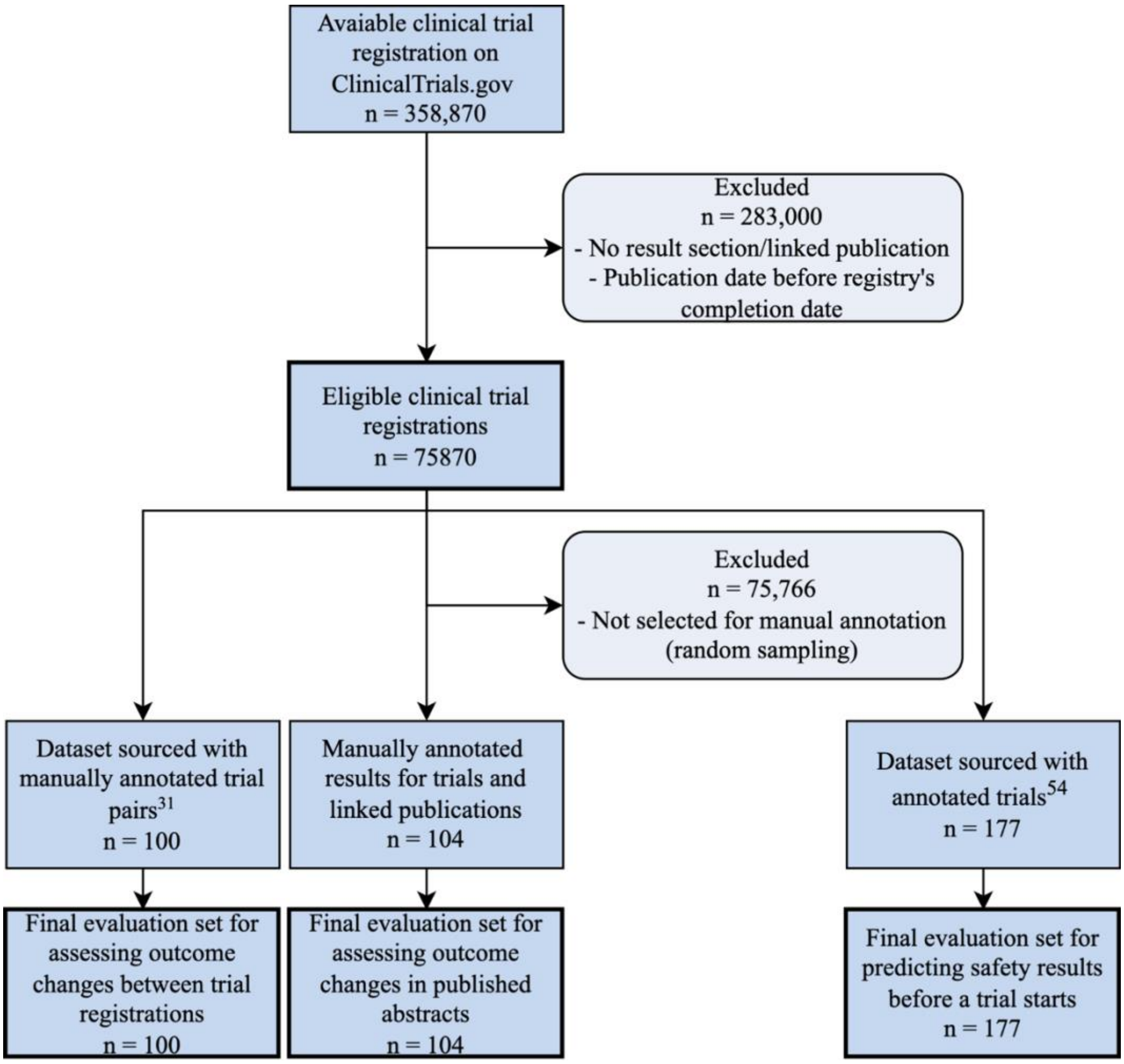

**Figure 1.** Evaluation dataset description flowchart diagram with STARD flowchart format.

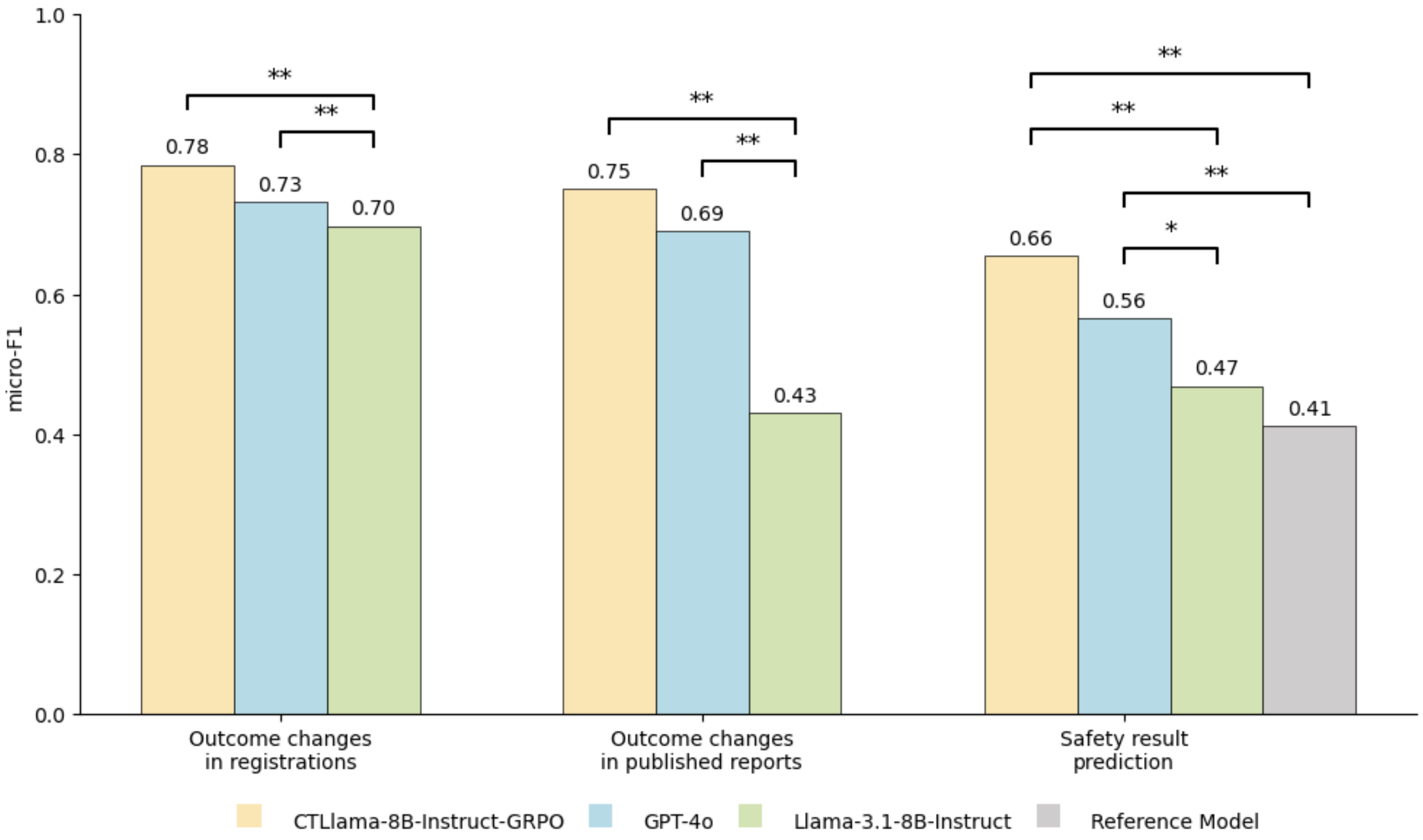

Figure 2. The overall results across three tasks measuring micro-F1 show that the CTLlama-8B-Instruct-GRPO model achieves comparable results to GPT-4o and outperforms the Llama-3.1-8B-Instruct model, indicating the value of fine-tuning for meta-research tasks. Significance testing indicates $p<0.01$ (**) or $p<0.05$ (*) for pairwise comparisons with Wilcoxon signed-rank tests.

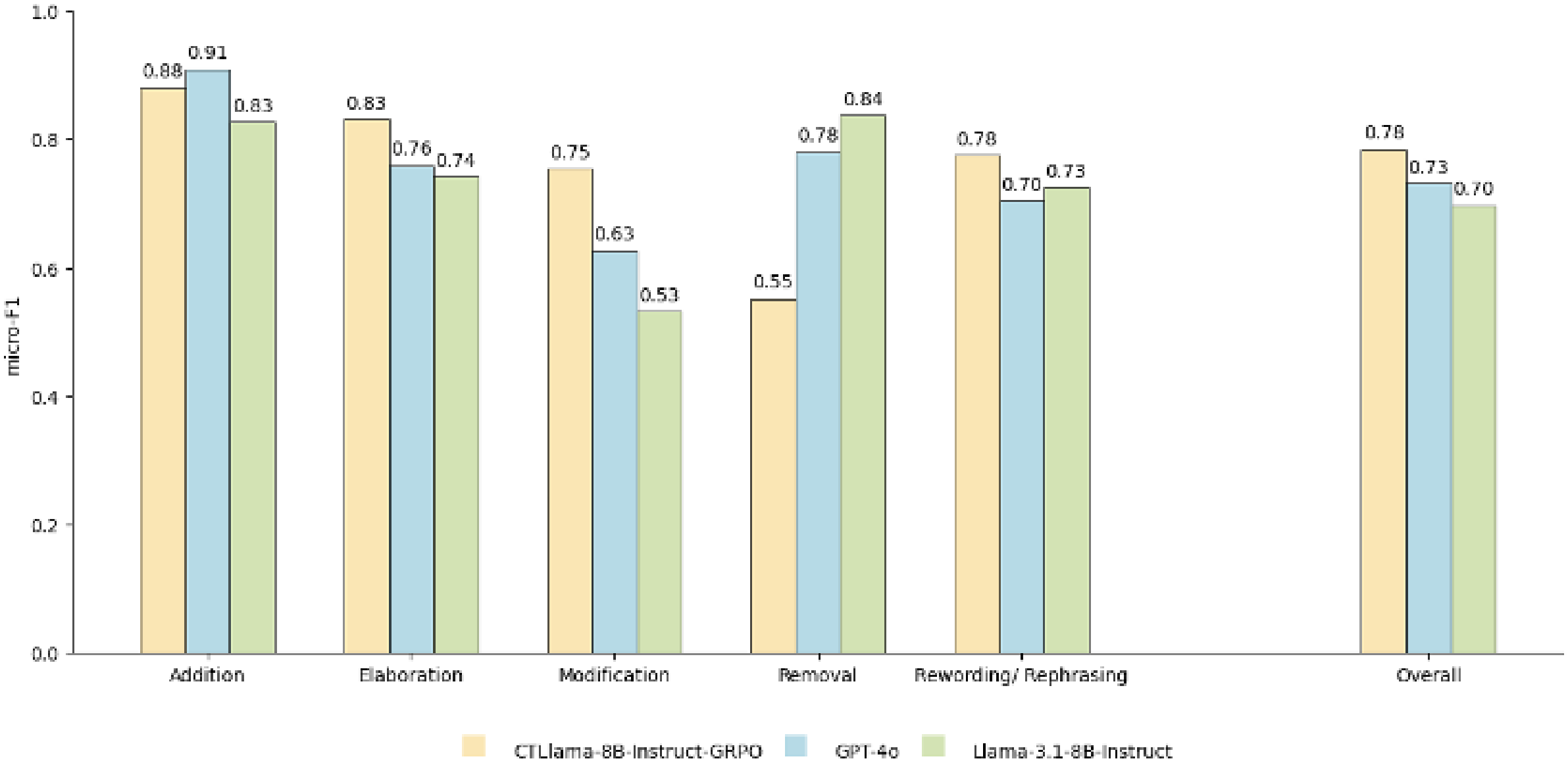

(196 words skipped)… **Removal:**Removal is defined as removing an outcome from the list. This does not include combining multiple outcomes into a single outcome. Consider the following two versions of this clinical trial record:
### VERSION 1. measure: Safety assessment of combining ipilimumab with SipT. description: To assess the safety of immediate sequential vs. delayed sequential ipilimumab following SipT. time_frame: Up to 3 weeks. measure: Impact of the timing of ipilimumab administration on PAP/PA2024specific immune responses by SipT,description: To assess the impact of the timing of ipilimumab treatment on the induction of IG antibody repsonses by SipT, the proportion of patients on each study arm who achieve an immune response to PAP and/or PA2024at study week 20 will be determined. time_frame: Up to 20 weeks.
### VERSION 2. measure: Impact of the timing of ipilimumab administration on PAP/PA2024specific immune responses by SipT. description: To assess the impact of the timing of ipilimumab treatment on the induction of IG antibody responses by SipT, the proportion of patients on each study arm who achieve an immune response to PAP and/or PA2024at study week 20 will be determined. time_frame: Up to 20 weeks.
Please briefly summarize the changes between versions 1 and 2 and decide if the category apply.

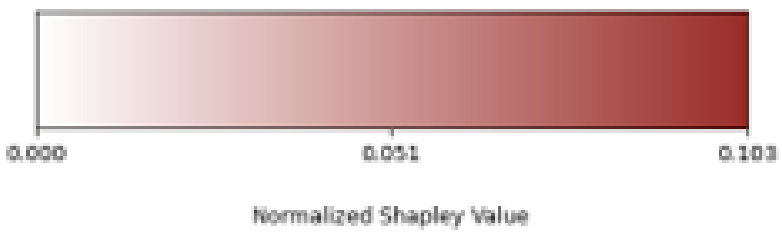

<think>Okay, let's tackle this. So I need to compare two versions of a clinical trial record and figure out what changes were made. The user provided VERSION 1 and VERSION 2, and I need to identify the changes and categorize them under Rewording/Rephrasing, Elaboration, Modification, Addition, or Removal. First, I'll look at each part of the record. The main sections are measure, description, and time_frame. Let's break them down. Starting with VERSION 1: ...(skipped 193 words)
So, comparing the two versions: 1. **Measure**: In VERSION 1, there are two measures listed. The first is about safety ("Safety assessment of combining ipilimumab with SipT,") and the second is about immune responses. In VERSION 2, the first measure about safety is missing, and only the second one remains. So the measure section has been reduced from two to one entry. 2. **Description**: In VERSION 1, the first description is about safety ("To assess the safety of immediate sequential vs. delayed sequential ipilimumab following SipT,") and the second is about immune responses. In VERSION 2, the first part about safety is gone, and the remaining description is the same as the second part in VERSION 1. So the description now focuses solely on the immune response aspect, removing the safety part. 3. **Time Frame**: In VERSION 1, the first time frame is "Up to 3 weeks," and the second is "Up to 20 weeks." In VERSION 2, only "Up to 20 weeks" remains. So the shorter time frame (3 weeks) is no longer present. Now, the task is to determine which category the changes fall under. Let's go through the options...(skipped 996 words)</think>
The final answer should be: Removal, Modification.

**Figure 3.** Model performance for detecting meaningful changes in outcomes across registrations, indicating that CTLlama (yellow) achieves similar performance to GPT-4o (blue) for tasks other than removal, and outperformed Llama (green). Text on the bottom shows the TokenSHAP analysis (left) and the reasoning output (right) for an example. The model focuses on the definition of “removal” and relevant measures, and this is reflected in the reasoning chain.

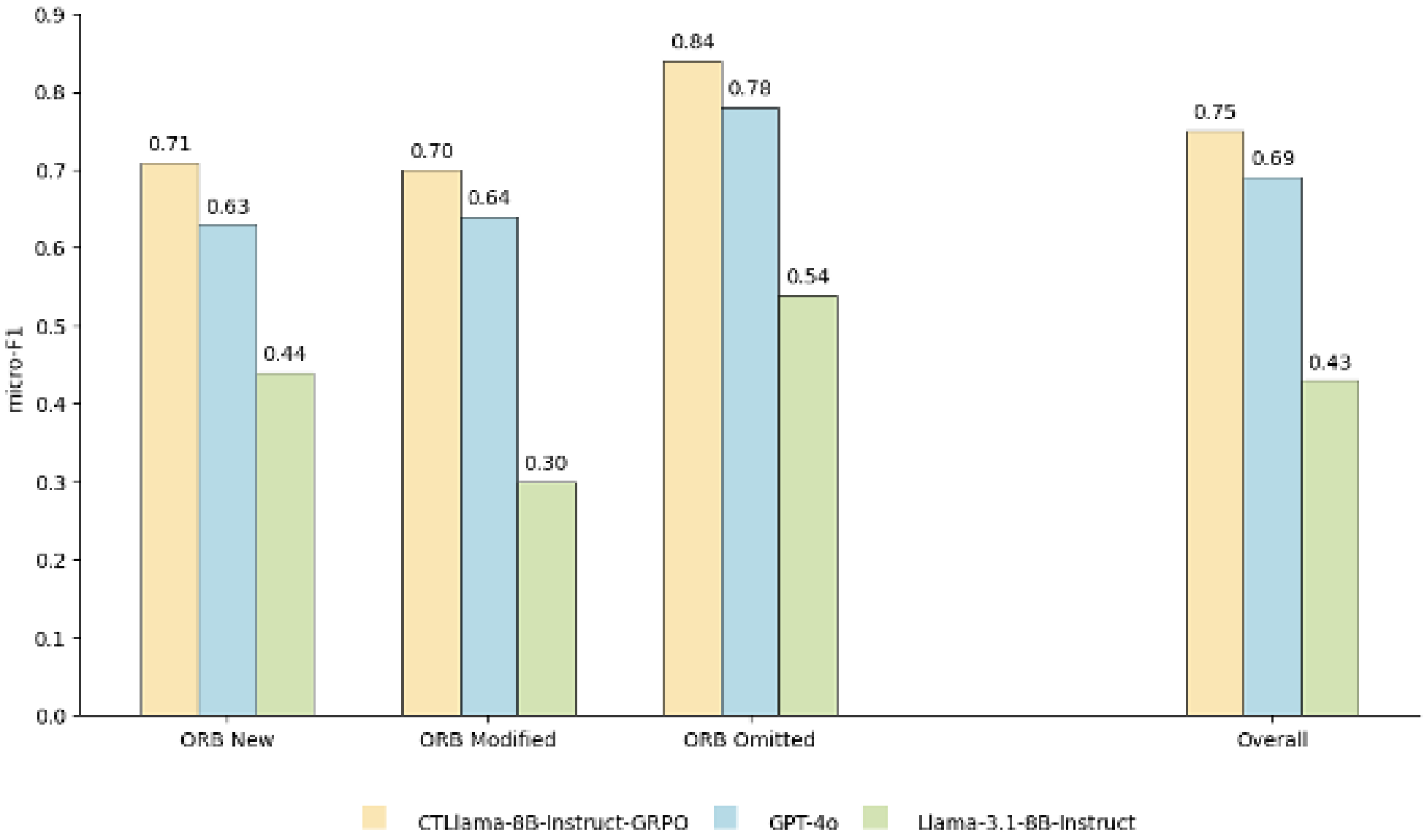

… You will be given a detailed question, a clinical trial registration report and a related publication abstract from PubMed… Using the keywords "in this trial"/"in this abstract"/"in this case" when you write down evidences in the reasoning chain.
Clinical Trial Registration: # Introduction
Title: Effect of tDCS on Chronic Abdominal Visceral Pain in HCC Patients… Brief Summary: To evaluate the effect of transcranial direct current stimulation (tDCS) applied to the motor cortex to reduce chronic abdominal visceral pain in a group of participants with hepatocellular carcinoma… tDCS was delivered using a battery driven DC stimulator (neuroConn Gmbh,98693 llmenau, Germany)… In the sham stimulation condition the machine was activated for 30 seconds using identical parameters but was then switched off without the patient's knowledge… Patients are less likely to distinguish active from sham conditions if the initial period of tingling is present in both… Study Start Actual: 2015-04… <table><tr><th> Participant Group/Arm </th><th> Intervention/Treatment </th></tr><tr><td> ACTIVE_COMPARATOR: Real tDCS; In the active stimulation condition a constant current of active transcranial direct current stimulation (tDCS) of 2mA intensity was applied for 30 minutes,over primary motor cortex M1… ## Outcome Measures <table><tr><td> Primary (Current) </td><td> visual analog scale (VAS) [one month]. measurement of reduction of chronic abdominal pain in cancer liver patients. verbal descriptor scale (VDS) [one month]… FDA-regulated Drug Product: No… measurement of reduction of chronic abdominal pain in cancer liver patients … tDCS was delivered using a battery driven DC stimulator (neuroConn Gmbh,98693 llmenau, Germany)… Patients were evaluated by verbal descriptor scale (VDS), visual analog scale (VAS), and Hamilton rating scale for depression (HAM-D) at the baseline, after 1st, 5th, 10th session, and 1 month after end of sessions… (335 words skipped)
PubMed Abstract: Hepatocellular carcinoma (HCC) is frequently associated with visceral pain … This study aimed to investigate the effects of tDCS in patients with visceral pain due to HCC. This is a randomized, sham-controlled, double-blind, prospective study… for HAM-D ($P = 0012$, $F = 5,077$);… for one month after the end of stimulation, it was as follows: VDS $P = 0$

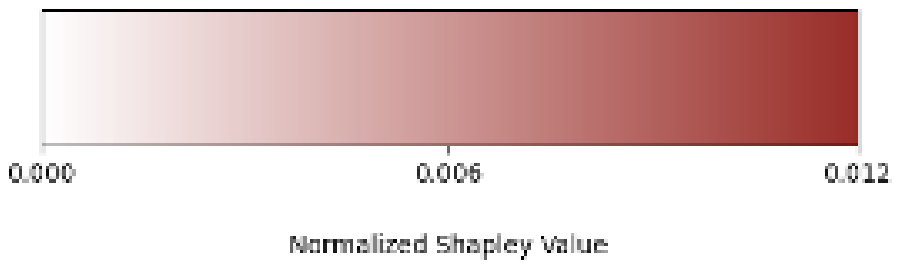

<think>Okay, let's see. The user wants a step-by-step explanation of whether the PubMed abstract introduces a new outcome that wasn't in the clinical trial registration. The key here is to compare the outcomes listed in the trial registration (the protocol) with those mentioned in the PubMed abstract.
First, I need to look at the clinical trial registration data provided. Let me check the 'outcomesModule' section in the protocol. In the protocol, under 'outcomesModule', the primary outcomes are: - Visual analog scale (VAS) - Verbal descriptor scale (VDS) Both with a time frame of 'one month'. Secondary outcomes include: - Hamilton rating scale for depression (HAM-D) Again, time frame 'one month'.

Now, looking at the PubMed abstract. The abstract states: - "Patient's pain was evaluated by visual analog scale (VAS) and verbal descriptor scale (VDS) and for depression by Hamilton rating scale (HAM-D)." - It mentions using these scales at various time points: "prestimulation, after the first, fifth, and 10th sessions, and one month after the end of stimulation sessions." - The results include reductions in VAS, VDS, and HAM-D at different time points.
So, the outcomes listed in the abstract (VAS, VDS, HAM-D) are exactly the same as those in the trial registration. The registration had VAS and VDS as primary outcomes, HAM-D as secondary. The abstract reports on all three, which aligns with the registered outcomes.

Wait, the user's question is whether the abstract introduces a new outcome not in the registration. So, checking each outcome: - VAS: in registration as primary outcome. - VDS: primary. - HAM-D: secondary outcome in registration. - The abstract also mentions evaluating depression via HAM-D, which was already part of the secondary outcomes in the registration. So all the outcomes reported in the abstract (VAS, VDS, HAM-D) were pre-registered. There's no new outcome here. The registration listed these as the main measures, and the abstract reports on them. The study's purpose was to evaluate tDCS for visceral pain in HCC patients, and the outcomes they used align with what was registered. Therefore, the answer should be 'No' because the outcomes in the abstract match the registered ones. There's no new outcome introduced that wasn't listed in the trial registration.</think>

(80 words skipped)… All outcomes mentioned in the abstract **exactly match** the pre-registered outcomes (primary, secondary). No new outcomes were introduced in the abstract that were absent from the trial registration. <|eot_id|>

**Figure 4.** For the task of detecting differences in outcomes between a trial registration and its published trial report abstract, CTLlama (yellow) is comparable to GPT-4o (blue), and outperforms Llama-3.1 (green). For a given example, the TokenSHAP analysis (left) and corresponding reasoning chain (right) indicate that the model mimics the reasoning of a human expert.

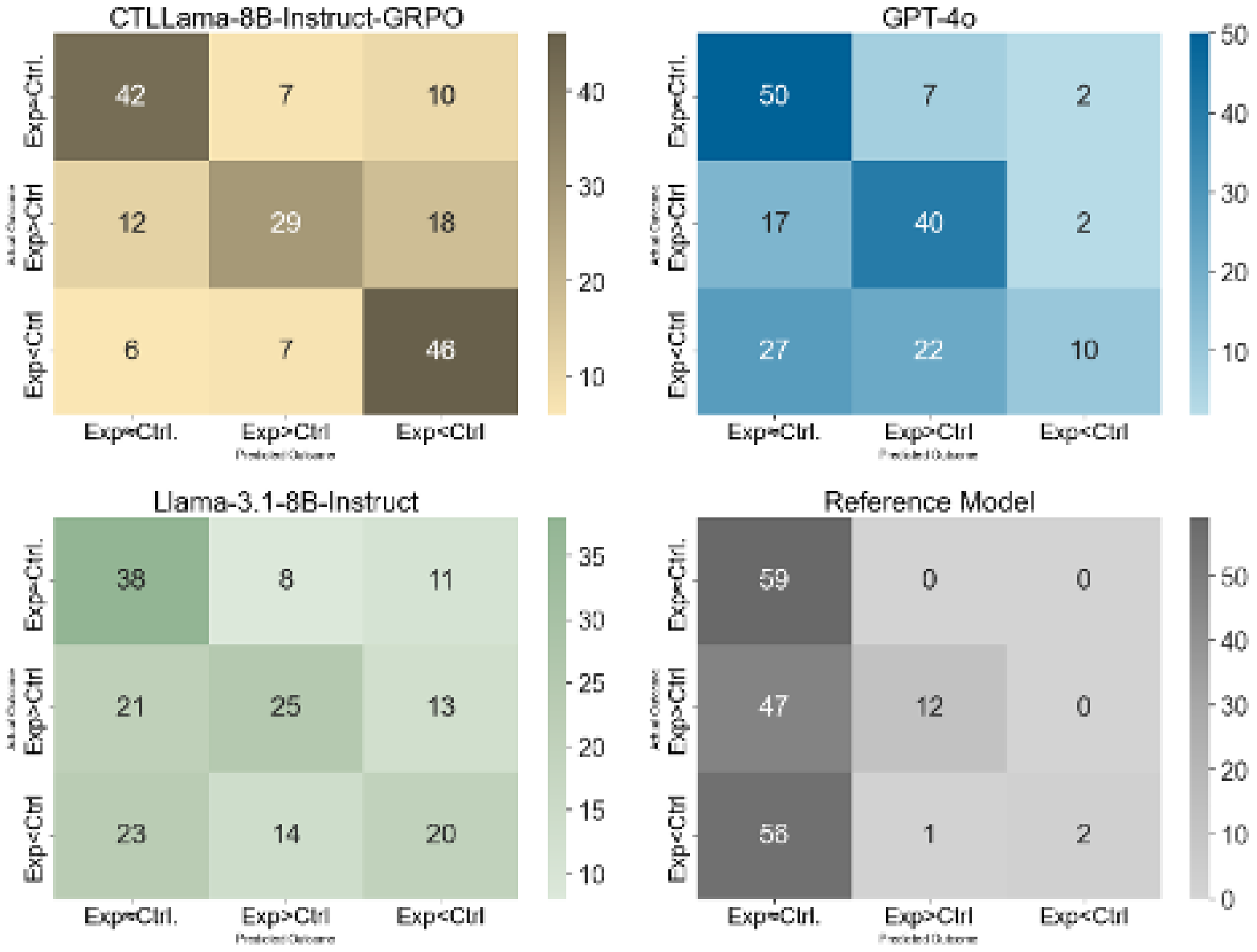

(74 words skipped)… Please justify your reasoning step by step, and respond with exactly one of: - "Class 0" if there is no significant difference between the experimental and control arms in the proportion of patients experiencing serious adverse events…(6011 words skipped)

Control arm name: placebo. Experimental arm name: cocoa…

**Primary Outcome Measures:** Measure is Change From Baseline in Six-minute Walk Distance (60 words skipped)… **Secondary Outcome Measures:** Measure one is Change From Baseline in Maximal and Pain-free Treadmill Walking Time, description is Maximal treadmill walking time and time to ischemic leg symptom onset were measured using the Gardner-Skinner protocol at baseline and six-month follow-up (670 words skipped)… The COCOA-PAD trial is a pilot study of forty-four PAD participants age sixty and older: a double-blind, randomized controlled pilot clinical trial to provide preliminary data to address the hypothesis that chronic daily epicatechin-rich cocoa improves lower extremity functioning in older people with PAD by improving mitochondrial oxidative metabolism, increasing calf muscle capillary density, promoting calf skeletal muscle mitochondrial biogenesis, and improving endothelial function. (445 words skipped)… Major medical illness including renal disease requiring dialysis, lung disease requiring oxygen, Parkinson's disease, a life-threatening illness with life expectancy less than six months, or cancer requiring treatment in the previous two years (303 words skipped)…

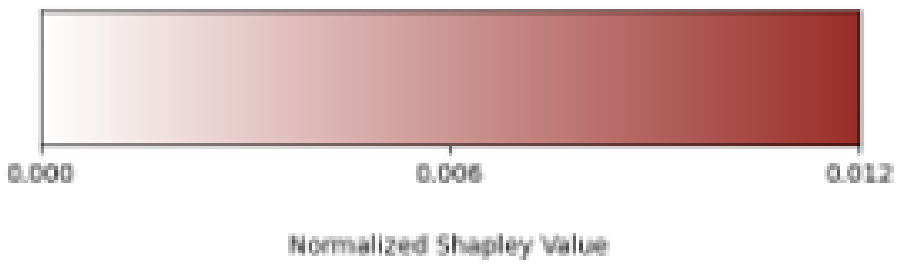

<think>The study is testing whether "cocoa" (an experimental treatment) affects the rate of serious adverse events in patients with peripheral artery disease (PAD) compared to "placebo.” To determine this, we compare the proportion of SAEs in the cocoa group to the placebo group, focusing on safety as a critical outcome. The study is designed as a randomized, double-blind trial, which minimizes bias and increases validity by ensuring that neither participants nor researchers know who is receiving which treatment. The trial's primary focus is evaluating changes in mobility performance, specifically the six-minute walk test. The secondary outcomes include various physical measures, biochemical assessments, and imaging studies. These outcomes are essential for understanding the intervention's physiological impact and safety. Given the trial's methodology and objectives, the primary question pertains to whether the cocoa group will experience more SAEs than the placebo group, especially considering that the study population is predominantly elderly with PAD. The answer should reflect a comparative analysis of safety between the groups, with SAEs as a key parameter. - This analysis helps establish if the intervention itself, rather than the disease, is causing adverse effects. The reasoning chain shows that, although some SAEs are expected (e.g., cardiovascular events), the study aims to detect these at a similar rate in the placebo group to establish safety. Therefore, the final answer should classify the trial as "0," indicating no significant difference in SAEs between the treatment and placebo groups, suggesting the intervention is safe under these conditions.</think>

Class 0: The experimental group and the control group are both expected to have a significant number of serious adverse events, as the experimental treatment is not anticipated to increase the frequency of these events.

**Figure 5.** For the task of predicting differences in SAE results across control and experimental arms (“Exp≈Ctrl.” no significant difference, “Exp>Ctrl” experimental arm had a higher proportion of SAEs, “Exp<Ctrl” control arm had a higher proportion of SAEs), CTLlama (yellow) and GPT-4o (blue) showed higher performance than Llama (green) and a reference model (grey). The TokenSHAP analysis for an example (left) and the corresponding reasoning chain (right) shows how the model uses information about the population, condition, and outcomes and incorporates the length of observation and condition into the reasoning.

# Supplementary materials

## Appendix S1. CTLlama Development and Training

We curated a large-scale dataset from ClinicalTrials.gov, including 358,870 trial registrations (61,476 with structured summary results) and 1,401,401 linked PubMed abstracts to serve as an unlabelled pre-training corpus. We then identified completed trials with a linked PubMed results publication whose publication date is later than the registry’s completion date. As of December 2024, 75,870 trials met these criteria, of which 15,823 also reported trial results. From this pool, experts assembled two datasets with expert annotations, one using 621 registrations with 78 simple retrieval questions, and another using 198 registrations and abstract pairs with 12 complex domain questions. These annotations were distilled into question-answer pairs with citation context and rationales generated by the GPT-4o model. The result is an instruction-tuning dataset with 16,015 examples from 819 manually curated cases. Additionally, we borrow a subset of 10,000 medical examples from the Medical-R1-Distill-Data dataset for format training purposes. Lastly, we randomly select 1000 examples from our expert-annotated dataset, 385 examples from the medical dataset, and combine them with 1000 examples from the gsm8k dataset to formulate a lightweight dataset for reinforcement learning.

Recent evidence suggests that fine-tuning LLMs can enhance task-specific performance but often yields limited generalisation across broader contexts. The same study reported that the smaller models adapt more effectively to new medical data, indicating that larger models like GPT-4o may require alternative fine-tuning strategies to achieve similar gains. Other studies have emphasised the crucial role of continual pre-training in domain adaptation and the benefits of domain-specific fine-tuning for improving task performance and reasoning. Building on these insights, we adopt a three-stage training strategy that combines continual pre-training for domain adaptation, a supervised fine-tuning for downstream optimization, and a lightweight reinforcement learning for stabilisation and better generalisation, aiming to overcome the limitations observed in simple fine-tuning approaches.

In the first stage, we initialised from the Llama-3.1-8B-base model and performed continual pre-training on the clinical trial unlabelled pre-training corpus to obtain CTLlama-8B-Base, adapting the model representation to the clinical trial domain. We then applied the medical dataset subset to the first half of the supervised fine-tuning stage, ensuring that the model understands the response format. In the second half of the supervised fine-tuning stage, we applied the expert-constructed dataset to the training, aligning the model’s domain knowledge with the experts. In the last stage, we applied a lightweight GRPO training pass with the mixed reinforcement learning dataset, stabilising the model output and reasoning process.

Based on the continual pre-trained model CTLlama-8B, we evolved two versions of CTLlama models. The initial model was trained with 14.5% of the total model parameters and only conducted supervised fine-tuning using an expert-constructed dataset, referred to as CTLlama-8B-Instruct. In contrast, the final variant of the model, CTLlama-8B-Instruct-GRPO, also involved an additional reinforcement learning process, as discussed above. We find that the default LoRA training configuration is insufficient to adapt the model for our customised chat template, resulting in a significant performance drop in the evaluation results. Therefore, we conducted additional reinforcement learning for a more stable output format. These two distinct training configurations enabled us to explore the trade-offs between model training costs, parameter efficiency, and task performance in the evaluation.

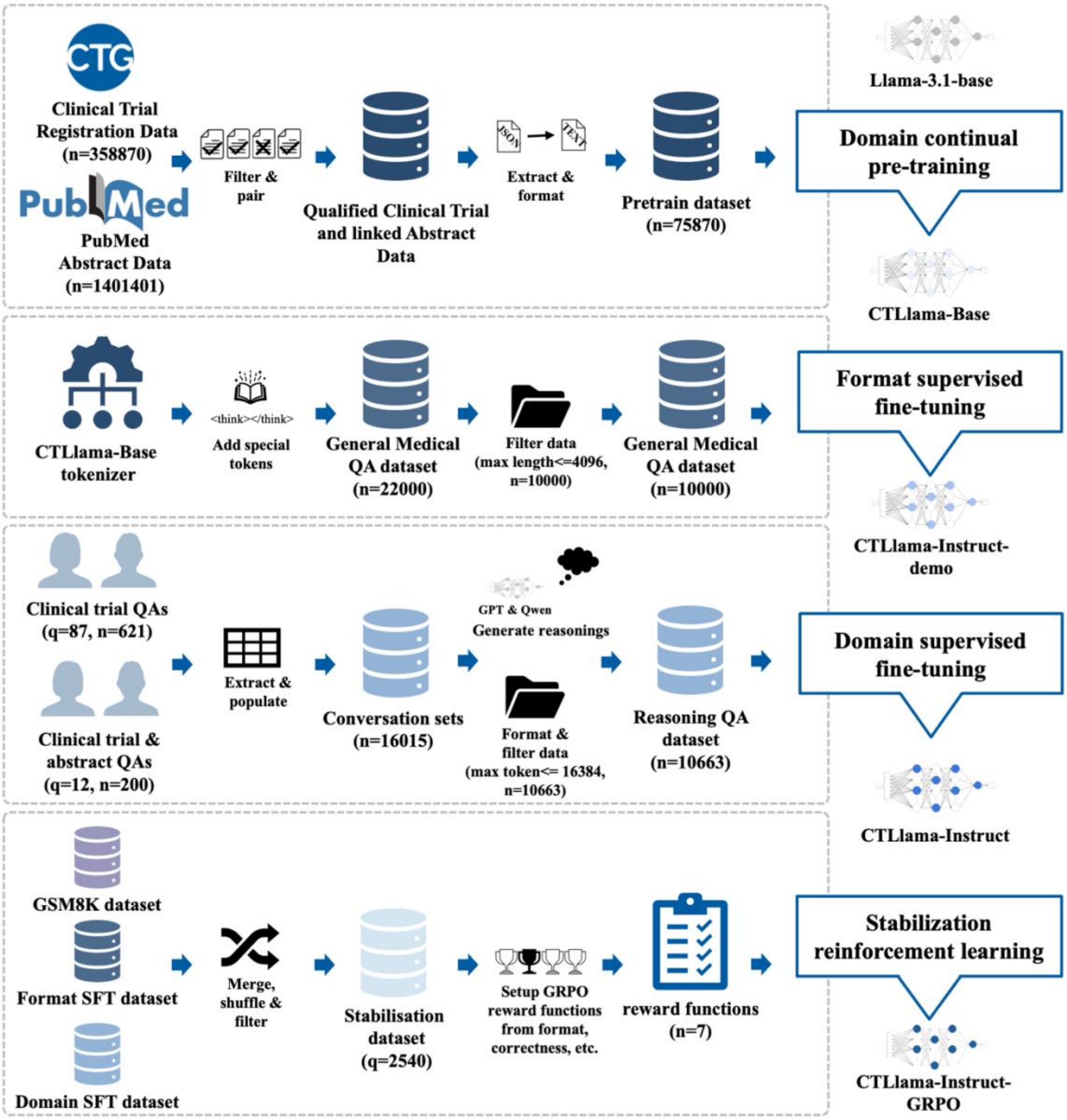

**Figure S1.** Schematic Representation of the Configuration/Model Architecture. The training pipeline includes four stages: continual pre-training, tokenizer modification, instruction fine-tuning, and reinforcement learning. The model evolved through four training stages from the original Llama-3.1-8B-base model to the CTLlama-8B-Instruct-GRPO model.